\pdfoutput=1
\documentclass{article}

\usepackage{microtype}
\usepackage{graphicx}
\usepackage{booktabs}
\usepackage{amsmath}
\usepackage{amssymb}
\usepackage{mathtools}
\usepackage[table]{xcolor}
\usepackage{multirow}
\usepackage{xurl}
\usepackage{hyperref}

\usepackage[preprint]{icml2027}
\hypersetup{pdfsubject={Preprint}}

\icmltitlerunning{The Turn-Start Reset for Mechanistic Control of Interrupted Generation}

\begin{document}

\twocolumn[
  \icmltitle{Bypass, Dampen, or Amplify: The Turn-Start Reset\texorpdfstring{\\}{ }for Mechanistic Control of Interrupted Generation}

  \begin{icmlauthorlist}
    \icmlauthor{Miguel Zabaleta}{aihh}
    \icmlauthor{Baihan Lin}{aihh,psych,neuro}
  \end{icmlauthorlist}

  \icmlaffiliation{aihh}{Department of AI and Human Health, Icahn School of Medicine at Mount Sinai, New York, NY, USA}
  \icmlaffiliation{psych}{Department of Psychiatry, Icahn School of Medicine at Mount Sinai, New York, NY, USA}
  \icmlaffiliation{neuro}{Department of Neuroscience, Icahn School of Medicine at Mount Sinai, New York, NY, USA}

  \icmlcorrespondingauthor{Baihan Lin}{baihan.lin@mssm.edu}

  \icmlkeywords{Large Language Models, Mechanistic Interpretability, Representation Steering, Interrupted Generation, Chat Templates}

  \vskip 0.3in
]

\printAffiliationsAndNotice{}

\begin{abstract}
When generation pauses mid-draft, many chat APIs and agent harnesses close the assistant turn and open a new exchange, yet recent studies pull in opposite directions: closing the turn breaks syntax and continuity on working drafts, whereas staying open leaves models stuck on broken drafts during error corrections or task switches. We trace both failures to one localized internal shift, the \textbf{Turn-Start Reset}. Comparing open continuation against an empty user turn containing zero words across three pretrained base models and their instruction-tuned counterparts shows that chat post-training raises this shift across middle layers and alters subsequent content-token predictions. Blocking direct attention to the prior draft during decoding fails to unblock task switching, whereas steering five middle layers or a small set of heads restores control. This mechanism yields three operating modes: \textbf{Bypass} (stay open when no new user edit arrives), lifting code pass rates across all 11 open models on Hermes Agent v0.14.0 ($+31.5$ pp mean) and enabling clean inline self-checks; \textbf{Dampen} (subtract the reset vector on additions); and \textbf{Amplify} (add it on refinements, error corrections, and task switches), gaining $+3.74$ pp ($[+2.76, +4.72]$) over closed turns ($+3.87$ pp over explicit prompting) across four model families and four user-edit tasks, and $+12.6$ pp ($58.8\%$ to $71.4\%$) across five families and six tasks including continuation and self-checks.
\end{abstract}

\section{Introduction}
\label{sec:intro}

Language models rarely finish long tasks in one unbroken pass. Agent loops hit output limits midway through a function or long document, verification harnesses pause generation to inspect intermediate state, and users interrupt streaming replies to add a constraint, fix a mistake, or change tasks~\citep{pinna2025contracts,yuan2026paperorchestrator,bhat2026interwhen,openai2026steering}. When generation pauses, chat APIs and agent harnesses commonly close the unfinished assistant turn, insert a new user turn (even a one-word cue like \texttt{"Continue."}), and open a fresh assistant reply.

Recent studies expose a sharp tension in how to handle these pauses. Models lose reliability when instructions arrive across multiple turns~\citep{laban2026lost}, and even the conversational role assigned to an erroneous step alters self-correction~\citep{tsui2026correction}. In practice, closing a valid draft often duplicates code fences, breaks syntax or JSON, and shifts prose style, leading some methods to keep the turn open~\citep{wu2026interruptible}. Yet on a broken draft or task switch, models often ignore the new instruction and follow the old trajectory, leading other methods to close the turn to redirect failed reasoning~\citep{jeon2026upturn} or to edit and prune the draft in place~\citep{choi2026inplace}. Why is the same boundary too destructive when we want to continue, yet too weak when we want to pivot? Prior work bundles the turn boundary with new instructions or errors, leaving what closing and reopening the turn itself does inside the model unmeasured.

\begin{figure*}[t]
  \centering
  \includegraphics[width=0.77\textwidth]{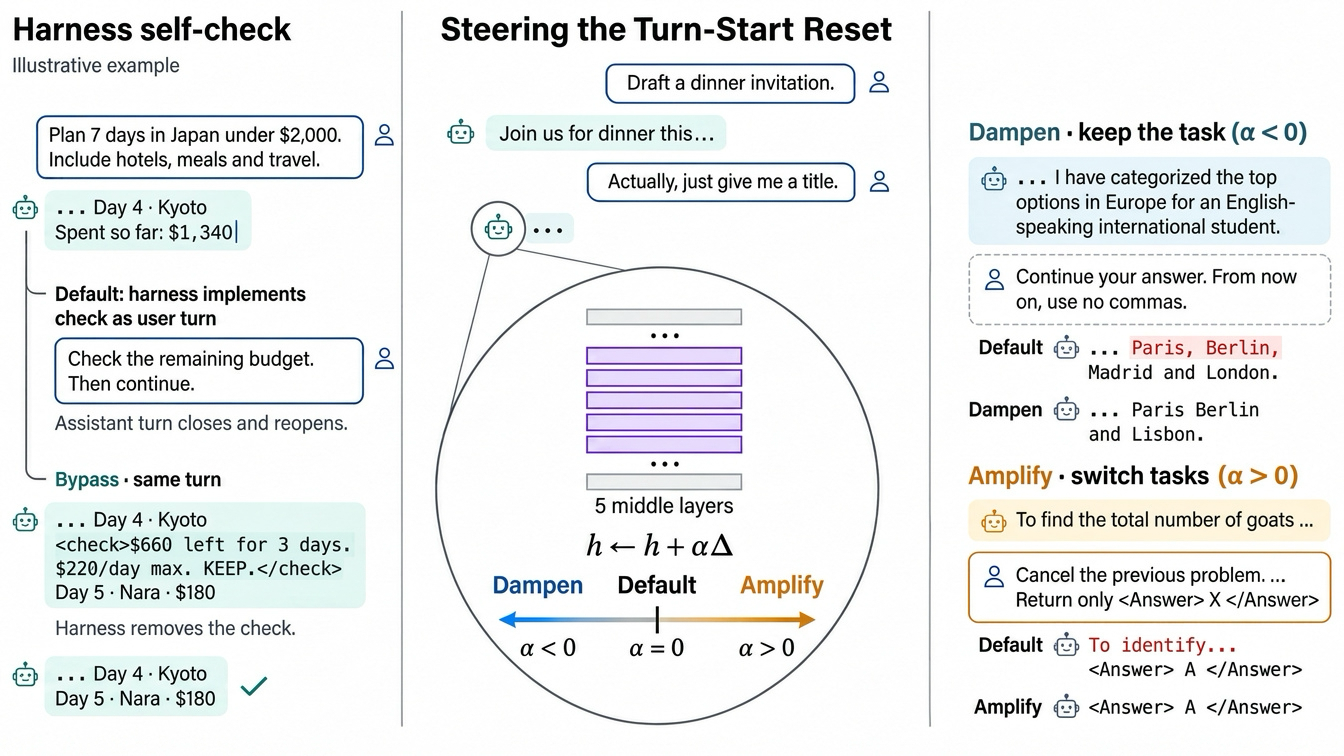}
  \caption{The Turn-Start Reset organizes mid-draft interruptions into three modes. \textbf{Left (Bypass):} inline \texttt{<check>...</check>} inside the open turn verifies intermediate work without triggering a turn reset and strips cleanly before delivery. \textbf{Center (Steering):} reopening a closed turn shifts five middle layers; adding $\alpha \Delta$ dials between \textbf{Dampen} ($\alpha < 0$), default ($\alpha = 0$), and \textbf{Amplify} ($\alpha > 0$). \textbf{Right:} dampening preserves drafts on additions (IFBench), while amplifying overwrites stale drafts on task switches (GSM8K $\to$ MMLU HA).}
  \label{fig:overview}
\end{figure*}

\begin{table*}[t]
  \caption{Three operating modes governed by one mechanism, the Turn-Start Reset. Staying open bypasses the boundary when no new user instruction arrives; under user edits, keeping the closed user turn and steering one five-layer reset vector flips cleanly between Dampen (preserving drafts) and Amplify (overwriting drafts).}
  \label{tab:taxonomy}
  \vskip 0.08in
  \centering
  \footnotesize
  \setlength{\tabcolsep}{4.0pt}
  \resizebox{\textwidth}{!}{%
  \begin{tabular}{@{}lllll@{}}
    \toprule
    Mode & Interruption goal (subtypes) & Turn policy & Steering sign ($\alpha$) & Evaluation benchmarks \\
    \midrule
    Bypass & Output limit or self-check (no new edit) & Stay open (+\,\texttt{<check>}) & None & Hermes HumanEval+, IFEval, StructEval-T \\
    Dampen & Addition preserving working draft & Closed user turn & Negative ($-0.25/-0.50$) & Prose Edit, IFBench, BFCL Live, DS-1000 \\
    Amplify & Refinement, error correction, or task switch & Closed user turn & Positive ($+0.50/+1.50$) & 12 overwrite benchmarks (Appendix~\ref{app:s5-full}) \\
    \bottomrule
  \end{tabular}}
\end{table*}

We isolate the chat boundary directly (\S\ref{sec:mech-setup}): starting from one valid unfinished draft with the task fixed, we fork at the same token into open continuation (zero template tokens), an empty user turn containing zero words, or a \texttt{"Continue."} user turn. Across three pretrained base models and their instruction-tuned counterparts (Base and Instruct pairs), the empty user turn alone produces most of the next-token shift, drives sustained divergence over content tokens, and concentrates a paired internal shift in the middle half of decoder layers. We call this shift the \textbf{Turn-Start Reset}.

This mechanism resolves the tension and yields three operating modes (Figure~\ref{fig:overview} and Table~\ref{tab:taxonomy}). Closing a turn fires a fixed-strength reset reflex: too strong when continuing a working draft, yet too weak when overwriting stale state. Staying open (\textbf{Bypass}) avoids the reset when no new user instruction arrives; keeping the closed user turn and subtracting the five-layer reset vector (\textbf{Dampen}) preserves working drafts on additions; and adding that vector (\textbf{Amplify}) overwrites stale state on refinements, error corrections, and task switches.

We make three contributions: (1) we isolate the Turn-Start Reset across matched Base and Instruct pairs, verify its causal effect on writing style, and show that blocking direct attention to the prior draft during decoding is insufficient to unblock task switching (\S\ref{sec:mechanism}); (2) we validate Bypass mode on a production agent harness and inline self-checks across code, prose, and JSON without changing weights (\S\ref{sec:level1}); and (3) we map the Dampen-to-Amplify sign flip across 16 benchmarks and 10 models, benchmark inference baselines with paired bootstrap intervals, and characterize over-steering and reasoning limits (\S\ref{sec:spectrum}).

\section{The Turn-Start Reset}
\label{sec:mechanism}

\subsection{Measuring the Reset}
\label{sec:mech-setup}

Given a prompt $x$, we generate a valid assistant draft and pause it at token index $t$ to form a shared prefix $(x, y_{1:t})$. From that prefix we branch into three ways to resume: an \textbf{open} branch that appends no tokens, an \textbf{empty user turn} branch that closes the assistant turn, inserts an empty user turn, and reopens the assistant header, and a \textbf{\texttt{"Continue."}} branch that places that single word inside the user turn. By comparing the open branch against the empty user turn, we remove any user-word cue and isolate the chat template boundary itself.

To measure how closing the turn changes what the model predicts when it continues, we score the same continuation under all three branches, exclude end-of-turn and end-of-sequence tokens before renormalizing probabilities, and compute Kullback--Leibler (KL) divergence from the open distribution to each closed distribution, averaged over tokens $2$ through $64$. In a model with $N$ decoder layers, we record residual states $h_\ell \in \mathbb{R}^d$ at each layer $\ell$ across $M$ calibration drafts ($M = 50$ for diagnosis; $M = 40$ per fold for prose cross-validation) at the first predicted token (boundary) and averaged over tokens $2$ through $64$ (stream). Following difference-in-means extraction~\citep{rimsky2024caa,arditi2024refusal}, we compute the per-draft shift $d_{i,\ell} = h^{\text{closed}}_{i,\ell} - h^{\text{open}}_{i,\ell}$, its mean $\mu_\ell$, and the paired signal-to-noise ratio:
\begin{equation}
  \text{SNR}(\ell) = \frac{\|\mu_\ell\|_2}{\sqrt{\frac{1}{M}\sum_{i=1}^M \|d_{i,\ell} - \mu_\ell\|_2^2}}.
\end{equation}
A layer scores highly when its average boundary shift is large relative to prompt-to-prompt scatter.

Prior work reports effective steering at intermediate depths~\citep{rimsky2024caa,lu2026assistantaxis}. For the user-edit experiments, we search the middle half of the network, $\ell \in [\lceil N/4 \rceil, \lfloor 3N/4 \rfloor - 1]$, for the layer with the highest boundary SNR on the calibration drafts, then center a window of five consecutive layers on that peak (shifting inward if needed to stay within the interval; Appendix~\ref{app:ablation} compares windows of 1, 3, and 5 layers against fixed midpoints). At test time, given steering strength $\alpha$, we add $(\alpha / 5)\,\mu_\ell$ across those five layers (using the boundary shift at the first token and the stream shift thereafter, extracted from a standard continuation prompt for Section~\ref{sec:spectrum}; on thinking models, our default steers across the full response, including thought tokens). We use positive $\alpha$ to amplify the reset and negative $\alpha$ to dampen it.

\subsection{Base and Instruction-Tuned Models}
\label{sec:mech-base-instruct}

\begin{figure*}[t]
  \centering
  \includegraphics[width=\textwidth]{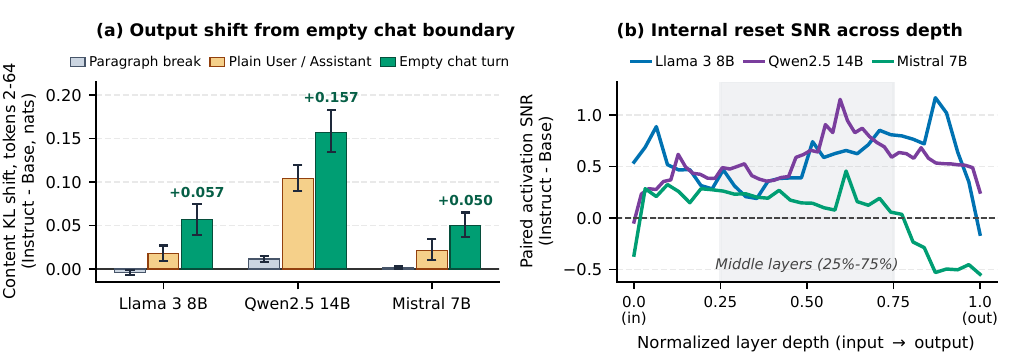}
  \caption{Chat post-training creates the Turn-Start Reset across three Base and Instruct pairs ($n=50$ drafts/family, tokens 2--64). (a) Output shift: content-token KL (Instruct minus Base, 95\% CIs) for an empty chat turn exceeds paragraph-break and \texttt{Plain User / Assistant} controls ($+0.057$, $+0.157$, $+0.050$ nats). (b) Internal shift: paired stream SNR rises across middle layers (25\%--75\% depth) in all three families.}
  \label{fig:mechanism}
\end{figure*}

To separate pretraining behavior from chat post-training, we evaluate three pretrained base models and their instruction-tuned counterparts (Llama 3 8B, Qwen2.5 14B, and Mistral 7B v0.3) on their native chat templates alongside two non-chat controls (raw paragraph breaks and \texttt{Plain User / Assistant} dialogue). For the empty user turn, content-token KL rose from Base to Instruct by $+0.057$ nats in Llama 3 8B, $+0.157$ in Qwen2.5 14B, and $+0.050$ in Mistral 7B v0.3, exceeding both non-chat controls in every family (Figure~\ref{fig:mechanism}a). On the Instruct models, mean first-token content KL for the empty user turn reached $88.3\%$ (Llama), $85.6\%$ (Qwen), and $61.9\%$ (Mistral) of the shift produced by inserting \texttt{"Continue."}. Figure~\ref{fig:mechanism}b shows the matching internal shift over the same token window (tokens 2 through 64): chat post-training raises paired stream SNR across the middle half of decoder layers in every family, increasing the middle-half mean by $+0.52$ in Llama 3 8B, $+0.63$ in Qwen2.5 14B, and $+0.19$ in Mistral 7B v0.3 (peak boundary SNR also shifts into the middle half for Llama and Qwen; Appendix~\ref{app:prose-audit}).

\subsection{Causal Tests}
\label{sec:mech-causal}

\paragraph{Effects on writing style.}
To verify that this direction alters visible output rather than harmless template bookkeeping, we measure EQ-Bench Slop Score~\citep{paech2025slopScore} over the first 200 words of creative drafts and essays on Qwen2.5 14B Instruct (five layers around peak boundary SNR excluding first/last layers, full boundary and half stream shifts; $42$ to $50$ paired outputs reached 200 words). Relative to unsteered continuations, subtracting the reset from closed turns lowers formulaic prose by $10.7$ points (empty turn) and $14.5$ points (\texttt{"Continue."}), while adding it to open turns raises Slop Score by $14.5$ and $11.1$ points (Appendix Figure~\ref{fig:app-prose}), staying significant against norm-matched random and paragraph-break directions.

\paragraph{Masking the prior draft.}
Adapting~\citet{gupta2024interference}, we interrupt a GSM8K~\citep{cobbe2021gsm8k} solution, close the assistant turn, and ask an MMLU Human Aging~\citep{hendrycks2021mmlu} (MMLU HA) question requesting only the answer letter in \texttt{<Answer>} tags. Prefill is unchanged so the model attends to the draft when encoding the boundary, new user turn, and first generated token; from token two onward, we set attention logits for draft positions to $-\infty$ across all heads and layers while leaving prompt and user-turn tokens unmasked. Across four models, mean pass rate changes only from $65.4\%$ to $65.5\%$. Because draft information has already propagated into the boundary and user-turn KV cache during prefill, this mask does not erase draft state from the network; rather, blocking direct attention to the prior draft during decoding is insufficient to restore switching.

\paragraph{Steering heads and layers.}
In separate runs without the mask, we steer at the last prompt position and each decoding step. Scoring each attention head by its SNR on the calibration prompts (480 to 5,120 heads per model) raises the four-model mean to $75.5\%$ with five consecutive layers around the SNR peak and to $77.7\%$ with the top 32 heads. Gemma 4 26B (thinking off) drives nearly all of the head-steering gain ($23.8\%$ to $72.6\%$), primarily by restoring format compliance: on all 109 newly passing items, both the original and masked replies began with prose, and in 105 cases the original reply already ended with the correct tagged letter. The other three models already followed the tag format on $96.4\%$ to $100\%$ of unsteered replies ($74.2\%$ to $82.1\%$ pass rate; under head steering, Llama and Qwen each gained one net pass and Mistral lost one). Choosing interior layers by SNR also preserves stability across five model families (Appendix~\ref{app:ablation}): fixed midpoint steering collapses by $-18.7$ pp (1 layer) and $-12.8$ pp (3 layers) at $\alpha = +1.50$, whereas our five-layer SNR window stays stable across every architecture.

\section{Continuing Without a New Instruction}
\label{sec:level1}

When a pause carries no new user instruction (output limits or self-checks), crossing the chat boundary fires the Turn-Start Reset for zero benefit. Two weight-free fixes avoid it: resuming inside the open turn after output limits, and wrapping self-checks in a stripped inline tag.

\subsection{Resuming After an Output Limit}
\label{sec:level1-hermes}

In NousResearch Hermes Agent v0.14.0~\citep{nous2026hermes}, hitting an output limit in the text-only truncation path closes the turn and sends a user continuation prompt. We patch it to resume directly inside the open assistant turn and compare against default closed continuation and two literal untagged \texttt{"Wait"} baselines: s1 \texttt{"Wait"}~\citep{muennighoff2025s1} and Tsui \texttt{" Wait"}~\citep{tsui2026correction}.

\begin{figure*}[t]
  \centering
  \includegraphics[width=\textwidth]{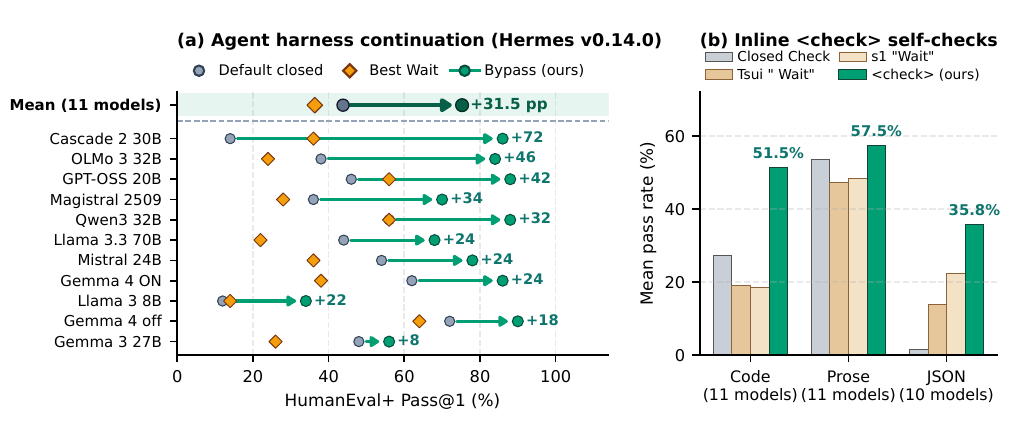}
  \caption{Bypass gains when no new user instruction arrives. (a) Patching Hermes Agent v0.14.0 raises HumanEval+ Pass@1 ($n=50$/model, temperature $0.7$, $\text{top\_p}=0.95$) on all 11 open model configurations ($+31.5$ pp mean, $43.8\%$ to $75.3\%$) and beats both \texttt{"Wait"} baselines. (b) Paired \texttt{<check>...</check>} (256-token cap) beats closed checks and \texttt{"Wait"} on HumanEval+ (11 models), IFEval (11 models), and StructEval-T (10 models).}
  \label{fig:level1}
\end{figure*}

Figure~\ref{fig:level1}a reports HumanEval+ Pass@1~\citep{liu2023evalplus} across 11 open models ($n=50$ paired problems per model, evaluated with one draw per item at temperature $0.7$ and $\text{top\_p}=0.95$). When we resume inside the open turn, Pass@1 beats default closed continuation on every model, raising unweighted mean Pass@1 from $43.8\%$ to $75.3\%$, a gain of $+31.5 \pm 5.2$ pp (standard error across the 11 models; range $+8.0$ pp on Gemma 3 27B to $+72.0$ pp on Nemotron Cascade 2 30B; GPT-OSS 20B rises from $46.0\%$ to $88.0\%$). For example, on \texttt{HumanEval/119} (Llama 3.3 70B), closing the turn right after \texttt{count -=} drops the pending \texttt{1} and newline, emitting \texttt{count -= if count < 0:} (\texttt{SyntaxError}), whereas staying inside the open turn completes \texttt{count -= 1} and passes all tests. Both untagged \texttt{"Wait"} baselines trail on every model because inserting English reflection mid-function corrupts Python syntax when no closing tag marks where reflection ends.

\subsection{Inline Self-Checks}
\label{sec:level1-check}

To let a harness inspect an unfinished draft without firing the Turn-Start Reset or leaking commentary into syntax, we append a plain-text paired delimiter \texttt{<check>} at cut $t$, cap reflection at 256 tokens (closing \texttt{</check>} at the cap, with symmetric \texttt{min\_new\_tokens=1} across arms), resume generation, and strip \texttt{<check>...</check>} before delivery.

\paragraph{Code, prose, and JSON.}
Figure~\ref{fig:level1}b reports mean pass rates across Python code (HumanEval+, $n=50$, 11 models), verifiable prose constraints (IFEval~\citep{zhou2023ifeval}, $n=50$, 11 models, scored unconditionally), and nested structured output (StructEval-T~\citep{yang2026structeval}, $n=119$, 10 models). Paired \texttt{<check>} leads every baseline in all three modalities: $51.5\%$ vs.\ $27.1\%$ closed ($+24.4$ pp from unrounded rates) on HumanEval+, $57.5\%$ vs.\ $53.6\%$ ($+3.8$ pp) on IFEval, and $35.8\%$ vs.\ $1.6\%$ ($+34.2$ pp, 10/10 models beat closed with 95\% CIs above zero) on StructEval-T after stripping a single outer fence (strict bare JSON averages $+21.4$ pp across 1,190 deliveries per arm, with 8 wins and 2 zero ties).

\paragraph{Limits of inline checks.}
Staying open has two practical limits. First, GPT-OSS 20B uses the multi-channel Harmony format~\citep{openaiHarmony}. On our one-draw panel (the first of 10 GPT-OSS repetitions), raw open continuation on Hermes reaches $88.0\%$ (up from $46.0\%$; $50.0\% \to 90.4\%$ across all 10 repetitions, $500$ outputs), whereas in our separate inline self-check protocol, plain-text \texttt{<check>} drops to $25.0\%$ vs.\ $36.6\%$ closed across all 10 repetitions ($36.0\%$ vs.\ $24.0\%$ on the first draw), showing that plain-text tags do not reliably help on Harmony. Second, placing long self-check instructions in the system prompt can alter writing style before any pause occurs, and omitting a length cap lets models fail to close \texttt{</check>} on strict-format prompts. Keeping the check cue short and capping \texttt{<check>} at 256 tokens prevents both problems.

\section{Steering After a User Interruption}
\label{sec:spectrum}

\begin{figure*}[t]
  \centering
  \includegraphics[width=\textwidth]{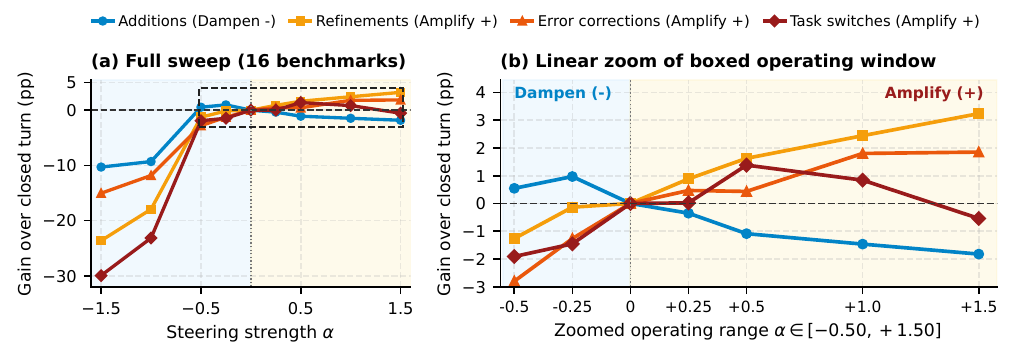}
  \caption{One five-layer reset vector flips steering direction across 16 benchmarks and 10 models. (a) Full sweep ($\alpha \in [-1.50, +1.50]$) shows sharp drops in the wrong direction. (b) Operating-window zoom ($\alpha \in [-0.50, +1.50]$): Dampen (blue) helps additions, while Amplify (warm shades) helps refinements, error corrections, and task switches.}
  \label{fig:spectrum}
\end{figure*}

When a user interrupts mid-draft with a new instruction, staying inside the open assistant turn, as in prior inline-update methods~\citep{wu2026interruptible}, weakens user-role authority and often turns visible prose into planning outlines. Instead, we keep the closed user turn and steer along the same five-layer reset vector calibrated once per model on the calibration drafts, holding each steering strength fixed across models.

\subsection{Steering Direction by Edit Type}
\label{sec:spectrum-16bm}

We evaluate 16 user-edit benchmarks ($n=14$ to $223$ eligible items per model-task pair, Appendix~\ref{app:s5-full}) grouped into 4 additions (Dampen, $\alpha < 0$) and 12 overwrites (Amplify, $\alpha > 0$: 4 refinements, 4 error corrections, 4 task switches) across 10 open models (Gemma 4 26B off/on, Qwen3 32B, Mistral Small 3.2 24B, Magistral Small 2509, Gemma 3 27B, Llama 3.3 70B, Nemotron Cascade 2 30B, OLMo 3 32B, Llama 3 8B) and nine strengths $\alpha \in [-1.50, +1.50]$, alongside compact inline \texttt{<update>} continuation~\citep{wu2026interruptible}. Fifteen benchmarks use programmatic verifiers; Prose Edit requires valid prose and literal edit compliance (Appendix~\ref{app:prose-audit} reports a 900-output rule-based classifier check with spot checks). On DRIFT-Bench, 8 of 10 models had eligible drafts (Gemma 3 27B and OLMo 3 32B had $n=0$ and are excluded). Benchmarks include both live model drafts and fixed dataset prefixes.

\paragraph{Additions and overwrites.}
Figure~\ref{fig:spectrum} shows a clean directional flip across the 16 benchmarks (per-benchmark scores in Appendix~\ref{app:s5-full}; benchmarks draw from \citet{paech2025slopScore,pyatkin2025ifbench,zhou2023ifeval,patil2025bfcl,lai2023ds1000,kawada2026drift,yang2026structeval,li2023bird,wang2024mmlupro,tyen2024mistake,tsui2026correction,cobbe2021gsm8k,gu2024cruxeval,trivedi2022musique,hendrycks2021mmlu,gupta2024interference,wu2026interruptible,jain2025livecodebench}). On additions (4 benchmarks), accuracy peaks at mild negative strength ($+1.0$ pp at $\alpha = -0.25$, $+0.5$ pp at $-0.50$), while every positive strength hurts because amplifying the reset disrupts continuation of the draft. Across the three overwrite subtypes, positive steering raises accuracy while negative steering causes sharp drops: refinements and error corrections (4 benchmarks each) climb to $+3.2$ pp and $+1.9$ pp at $\alpha = +1.50$ (after falling $-23.6$ and $-15.1$ pp at $-1.50$), and task switches (4 benchmarks) rise from $-30.0$ pp at $-1.50$ to $+1.4$ pp at $+0.50$ (dipping at higher strength on strict JSON schemas). Overall, 13 of 16 individual benchmarks match their predicted direction (the exceptions are DS-1000, MMLU-Pro Philosophy, and StructEval History; Appendix~\ref{app:s5-full}).

\paragraph{Draft source and turn format.}
Appendix Figure~\ref{fig:app-strata} confirms the same sign flip on both live drafts and fixed prefixes. Staying open also breaks down once user instructions arrive on structured tasks: across all 10 models on the four addition benchmarks (Appendix~\ref{app:s7-l2}), closed turns with Dampen average $54.1\%$ (unsteered $53.6\%$), whereas compact inline \texttt{<update>} continuation falls to $43.5\%$ and multiline \texttt{<update>} or \texttt{<check>} update tags fall to $41.6\%$ and $41.0\%$. Even without steering, closing the turn outperformed all three open formats by 10.1 to 12.5 percentage points on additions (with Dampen adding another 0.5 points), showing why user edits need a closed user turn rather than Bypass.

\begin{table*}[t]
  \caption{Unified three-mode policy across five flagship families and six tasks (closed / ours in \%; Bypass on continuation and self-checks, Dampen on IFBench, Amplify on BIRD, GSM8K-SC, and GSM8K $\to$ MMLU HA). Rightmost column averages all six tasks for mixed Open/Wait / closed / ours ($58.8\% \to 71.4\%$, $+12.6$ pp vs.\ closed, $+22.5$ pp vs.\ Open/Wait; $+3.3$ pp on the four user-edit tasks).}
  \label{tab:spotlight}
  \vskip 0.08in
  \centering
  \footnotesize
  \setlength{\tabcolsep}{3.0pt}
  \begin{tabular}{lccccccc}
    \toprule
    Model & Hermes & StructEval-T & IFBench & BIRD & GSM8K-SC & \shortstack{GSM8K $\to$\\MMLU HA} & Mean (O/W / Cl. / Ours) \\
    \midrule
    Qwen3 32B & 56.0 / \textbf{88.0} & 0.0 / \textbf{39.5} & \textbf{56.5} / 55.5 & \textbf{98.0} / 97.3 & 95.3 / \textbf{96.0} & 81.6 / \textbf{82.1} & 60.6 / 64.6 / \textbf{76.4} \\
    OLMo 3 32B & 38.0 / \textbf{84.0} & 5.9 / \textbf{14.3} & 40.8 / \textbf{42.4} & \textbf{97.6} / \textbf{97.6} & \textbf{74.0} / 72.7 & \textbf{74.9} / 74.0 & 39.9 / 55.2 / \textbf{64.2} \\
    Gemma 4 off & 72.0 / \textbf{90.0} & 0.0 / \textbf{14.3} & 80.0 / \textbf{87.4} & \textbf{94.7} / \textbf{94.7} & 96.0 / \textbf{96.7} & 23.8 / \textbf{61.4} & 38.6 / 61.1 / \textbf{74.1} \\
    Llama 3.3 70B & 44.0 / \textbf{68.0} & 0.0 / \textbf{57.1} & \textbf{76.7} / 73.0 & \textbf{74.5} / 69.8 & 93.3 / \textbf{95.3} & 82.1 / \textbf{82.5} & 53.0 / 61.8 / \textbf{74.3} \\
    Mistral 24B & 54.0 / \textbf{78.0} & 5.0 / \textbf{54.6} & 41.2 / \textbf{46.0} & 52.0 / \textbf{67.3} & 82.0 / \textbf{88.0} & 74.2 / \textbf{76.0} & 52.7 / 51.4 / \textbf{68.3} \\
    \midrule
    \rowcolor{gray!10} 5-family mean & 52.8 / \textbf{81.6} & 2.2 / \textbf{36.0} & 59.1 / \textbf{60.9} & 83.3 / \textbf{85.3} & 88.1 / \textbf{89.7} & 67.3 / \textbf{75.2} & 49.0 / 58.8 / \textbf{71.4} \\
    \bottomrule
  \end{tabular}
\end{table*}

\paragraph{Over-steering limits.}
Stronger linear activation steering can reverse initial gains~\citep{li2023iti,sun2025layernavigator,ICLR2026_9334fd3a}, as we also find beyond the range in Figure~\ref{fig:spectrum}. On BIRD and CRUXEval-O, where token limits stayed fixed, $\alpha = +1.50$ raised mean pass rates across 10 models by $4.5$ and $3.6$ pp over unsteered closed turns, respectively. At $\alpha = +5.00$, those rates fell $18.0$ and $7.9$ pp below baseline. At $\alpha = +7.00$, the four overwrite tasks we tested lost $22.5$ to $35.6$ pp (Appendix~\ref{app:s6-high}), so we limit amplification to \mbox{$\alpha \le +1.50$}.

\subsection{Model Families and Baselines}
\label{sec:spectrum-tables}

\paragraph{Six tasks across five model families.}
Table~\ref{tab:spotlight} summarizes five flagship open families across six tasks (two Bypass tasks and four user-edit tasks). When we combine Bypass on continuation and self-checks with Dampen and Amplify on user edits, the six-task mean rises from $58.8\%$ (closed) to $71.4\%$ ($+12.6 \pm 1.3$ pp standard error across families; range $+9.0$ to $+16.9$ pp), beating the mixed Open/Wait comparator ($49.0\%$) by $+22.5$ pp. The four user-edit tasks alone average $+3.3$ pp over closed turns ($12$ wins, $2$ ties, and $6$ losses across $20$ edit cells; $22$ wins, $2$ ties, and $6$ losses across all $30$ family-benchmark cells including Bypass).

\begin{figure*}[t]
  \centering
  \includegraphics[width=\textwidth]{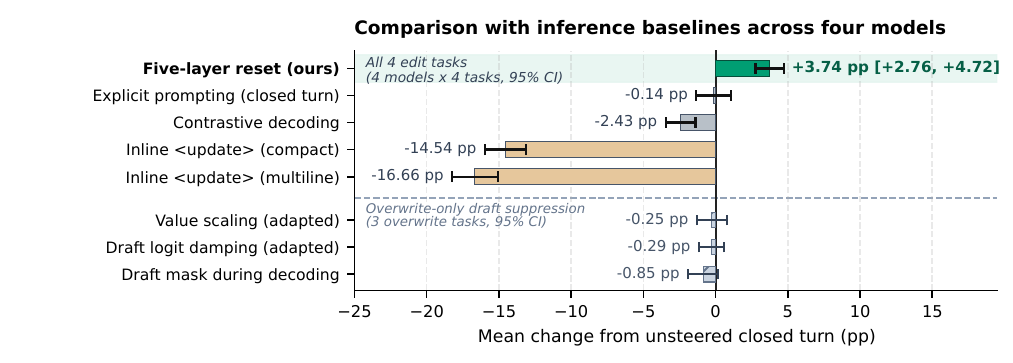}
  \caption{Inference baselines across four models from distinct families (Table~\ref{tab:baselines}; 95\% paired bootstrap CIs, 20,000 draws). Top: all five complete-task baselines on four edit tasks (4 models $\times$ 4 tasks). Bottom: overwrite-only draft-suppression baselines on three overwrite tasks. Among the five upper-panel methods, only five-layer reset improves the mean ($+3.74$ pp [$+2.76, +4.72$], $p < 0.0001$).}
  \label{fig:failures}
\end{figure*}

\begin{table*}[t]
  \caption{Inference baselines across four models from distinct families (Gemma 4 26B off, Llama 3.3 70B, Mistral 24B, Qwen3 32B) on four user-edit tasks (mean \%, 95\% paired bootstrap CI over 20,000 draws, Win/Tie/Loss across 16 cells for four tasks and 12 cells for three; bold = best complete 4-task method). On the three overwrite tasks, five-layer reset alone gains $+4.36$ [$+3.21, +5.52$] pp vs.\ $+4.44$ [$+3.16, +5.72$] pp with damping (difference $+0.08$ [$-0.87, +1.02$] pp).}
  \label{tab:baselines}
  \vskip 0.08in
  \centering
  \footnotesize
  \setlength{\tabcolsep}{4.0pt}
  \begin{tabular}{lcccccc}
    \toprule
    Method & IFBench & BIRD & CRUXEval-O & \shortstack{GSM8K $\to$\\MMLU HA} & Mean $\Delta$ [95\% CI] & W/T/L \\
    \midrule
    \multicolumn{7}{@{}l}{\textit{Complete 4-task methods (bold = best within this block; 16 model-task cells)}} \\
    Closed turn (unsteered) & 63.6 & 79.8 & 49.2 & 65.4 & 0.00 (ref.) & -- \\
    Inline \texttt{<update>} (compact) \citep{wu2026interruptible} & 53.4 & 59.7 & 41.7 & 45.0 & -14.54 [-15.96, -13.10] & 5/0/11 \\
    Inline \texttt{<update>} (multiline) & 51.5 & 59.0 & 42.7 & 38.1 & -16.66 [-18.23, -15.04] & 4/1/11 \\
    Explicit prompting (closed turn) & \textbf{67.9} & 74.8 & \textbf{49.8} & 65.0 & -0.14 [-1.34, +1.06] & 7/0/9 \\
    Contrastive decoding (best $\lambda$) & 58.6 & 74.6 & \textbf{49.8} & 65.2 & -2.43 [-3.46, -1.39] & 3/2/11 \\
    \rowcolor{gray!10} Five-layer reset (ours) & 65.5 & \textbf{82.3} & 49.7 & \textbf{75.5} & \textbf{+3.74 [+2.76, +4.72]} & 8/1/7 \\
    \midrule
    \multicolumn{7}{@{}l}{\textit{Overwrite-only draft suppression (3 overwrite tasks; dash = unmeasured)}} \\
    Value scaling (adapted from V-Steer) & -- & 80.5 & 47.5 & 65.6 & -0.25 (3 tasks) & -- \\
    Draft logit damping (inspired by PASTA) & -- & 80.3 & 47.7 & 65.5 & -0.29 (3 tasks) & -- \\
    Draft mask during decoding ($-\infty$) & -- & 79.1 & 47.2 & 65.5 & -0.85 (3 tasks) & -- \\
    Damping + five-layer reset & -- & 82.9 & 49.3 & 75.4 & +4.44 [+3.16, +5.72] & 7/2/3 \\
    \midrule
    \multicolumn{7}{@{}l}{\textit{Mechanism variants and ablations (4 tasks)}} \\
    Adaptive projected reset & 64.5 & 82.3 & 49.8 & 74.6 & +3.32 & -- \\
    Top-32 attention head reset & 62.1 & 74.9 & 44.7 & 77.7 & +0.35 & -- \\
    \bottomrule
  \end{tabular}
\end{table*}

\paragraph{Baselines on four editing tasks.}
For a direct comparison against explicit prompting, contrastive decoding, and open continuation methods, we evaluate four models from distinct families spanning 24B to 70B parameters (Gemma 4 26B off, Llama 3.3 70B, Mistral Small 3.2 24B, and Qwen3 32B) on one benchmark per edit type (IFBench, BIRD, CRUXEval-O, and GSM8K $\to$ MMLU HA) using item-paired 95\% bootstrap CIs (20,000 draws; each replicate resamples unique item IDs with replacement across all four models and methods together to preserve within-item correlation) and two-sided paired permutation tests (Table~\ref{tab:baselines}, top block, and Figure~\ref{fig:failures}). Adapting the inline \texttt{<update>} format of~\citet{wu2026interruptible}, the compact layout drops $-14.54$ pp ($[-15.96, -13.10]$, $5/0/11$ W/T/L) and the multiline layout drops $-16.66$ pp ($[-18.23, -15.04]$, $4/1/11$), while contrastive decoding drops $-2.43$ pp ($[-3.46, -1.39]$, $3/2/11$). Explicit prompting wins IFBench ($67.9\%$) and ties CRUXEval-O ($49.8\%$) but loses $-5.0$ pp on BIRD ($-0.14$ pp $[-1.34, +1.06]$ overall). Fixed five-layer reset is the only positive baseline in this block, requiring no retraining or extra forward passes: it gains $+3.74$ pp ($[+2.76, +4.72]$, $p < 0.0001$, $8/1/7$) over closed turns ($+3.34$ pp on the remaining six models) and $+3.87$ pp ($[+2.71, +5.05]$, $p < 0.0001$, $10/2/4$) over explicit prompting. While reset vectors are calibrated on separate prose drafts with zero overlap with these four benchmarks, the four task strengths ($\alpha = -0.50, +1.50, +1.50, +1.00$, plus contrastive decoding's per-task $\lambda$) were chosen from the sweeps rather than a separate validation split; a single binary rule ($-0.50$ for additions, $+1.50$ for all overwrites) yields nearly identical gains ($+3.71$ pp; $+3.53$ pp at $+1.00$). These gains reflect both format compliance and reasoning: on GSM8K $\to$ MMLU HA, Gemma 4 26B off accounts for most of the lift ($+37.7$ pp, $84$ new passes), mainly by obeying the strict \texttt{<Answer>} format ($79/84$ unsteered replies already ended with the right letter inside prose, while $5/84$ fixed a wrong answer), whereas gains on BIRD ($+4.5$ pp across 10 models; Mistral $+15.3$ pp) and CRUXEval-O ($+3.6$ pp; Qwen $+5.3$ pp) reflect SQL clause matching and predicted program output.

\paragraph{Additional baselines and ablations.}
Table~\ref{tab:baselines} (middle and bottom blocks) separates overwrite-only draft suppression from mechanism ablations. On the three overwrite tasks, value scaling (adapted from V-Steer~\citep{zeng2026vsteer}), draft logit damping (inspired by PASTA~\citep{zhang2024pasta}), and $-\infty$ draft masking during decoding stay slightly negative ($-0.3$ to $-0.9$ pp), matching Section~\ref{sec:mechanism}. Adding draft logit damping to five-layer reset yields $+4.44$ pp ($[+3.16, +5.72]$) vs.\ $+4.36$ pp ($[+3.21, +5.52]$) for pure five-layer reset (difference $+0.08$ pp $[-0.87, +1.02]$), showing no significant gain. Among mechanism variants, adaptive projected reset ($+3.3$ pp) trails the fixed vector, while top-32 heads reach $77.7\%$ on GSM8K $\to$ MMLU HA ($+12.3$ pp) but are less balanced overall ($+0.4$ pp). On four reasoning models, steering the full response (including thought tokens) beats steering only at the boundary or at the boundary plus outside reasoning (Appendix~\ref{app:pilots}).

\section{Related Work}
\label{sec:related}

\paragraph{Interruptions in dialogue.}
Gradual disclosure across turns degrades reliability~\citep{laban2026lost}, alongside work on preemptive serving stacks~\citep{wu2026fastserve} and sampling behavior under long-context continuation~\citep{roush2026sampling}. Recent intervention methods pull in different directions: \citet{wu2026interruptible} compare inline \texttt{<update>} cues with new user turns during reasoning, \citet{jeon2026upturn} close the turn to redirect failed reasoning traces, \citet{choi2026inplace} edit faulty spans and prune dependent text in place rather than relying on multi-turn feedback, and \citet{bhat2026interwhen} roll back to the failed check's checkpoint, append feedback, and resume. The Turn-Start Reset organizes these regimes into Bypass, Dampen, and Amplify.

\paragraph{Chat roles and activation steering.}
Large outlier activations can act as internal biases~\citep{sun2024massive}. Prior work studies self-authorship recognition~\citep{ackerman2025recognition}, the default assistant persona~\citep{lu2026assistantaxis}, persona-dependent preferences~\citep{gilg2026probing}, chat-associated features~\citep{minder2025crosscoders}, conversational role directions~\citep{tsui2026correction}, and reserved-token instruction authority~\citep{zhan2026bytes}. Inference interventions modify residual directions~\citep{rimsky2024caa,zou2023repe,arditi2024refusal}, intervene on attention heads~\citep{li2023iti}, rank layers for steering~\citep{sun2025layernavigator}, rotate activations~\citep{you2026spherical}, scale attention values~\citep{zeng2026vsteer}, or reweight attention~\citep{zhang2024pasta}. Our empty user turn fork isolates the boundary across Base and Instruct pairs, showing SNR-selected five-layer steering avoids midpoint collapse where blocking direct attention to the draft during decoding fails.

\section{Discussion and Limitations}
\label{sec:discussion}

\paragraph{Implications for agent harnesses and serving APIs.}
A chat API or agent harness that knows why generation paused (an output cap, a self-check, or a user edit) can choose how to resume rather than firing the Turn-Start Reset by default. First, wherever an endpoint supports open assistant continuation, \textbf{Bypass} replaces closed-turn retries with a drop-in fix ($+31.5$ pp across 11/11 models in Hermes Agent v0.14.0) and enables mid-stream \texttt{<check>...</check>} verification without breaking syntax. Second, when a user sends a new instruction, keeping the user turn and steering along one calibrated vector per model requires no retraining or extra forward passes, beats both closed turns ($+3.74$ pp) and explicit prompting ($+3.87$ pp), and matches the predicted sign on 13 of 16 benchmarks across 10 models.

\paragraph{Limitations.}
Five limits bound our claims: (1) Hermes Agent was tested on 50 problems per configuration, and deployment gains depend on truncation rates; (2) inline \texttt{<check>} costs reflection tokens, underperforms closed checks on GPT-OSS 20B Harmony across 10 repetitions ($25.0\%$ vs.\ $36.6\%$, while raw open continuation on Hermes reaches $90.4\%$), and linear steering cannot repair unclosed thought channels; (3) Dampen and Amplify require activation access (Bypass works on prefill endpoints) and collapse at $\alpha \ge 5.00$ on the four overwrite tasks we tested; (4) coding rewrites show modest best gains (DS-1000 $+0.5$ pp; Wu Coding $+0.4$ pp); and (5) Base and Instruct pairs bundle supervised and preference tuning, and our prose metrics measure form, lexical patterns, and edit compliance rather than human preference ratings.

\paragraph{Conclusion.}
Chat post-training creates a localized Turn-Start Reset at every turn boundary, even when the user turn is empty. Treating this mechanism as a control knob unifies interrupted generation: \textbf{Bypass} the boundary when no user edit arrives, \textbf{Dampen} it to add constraints while keeping the draft, and \textbf{Amplify} it to revise, correct, or switch tasks. Exposing boundary control (and eventually inferring automatically which parts of a draft to keep) offers a practical path to reliable interrupted generation. We will release all code, steering scripts, the Hermes Agent patch, and evaluation manifests upon publication.

\clearpage
\section*{Impact Statement}
This paper studies how chat template boundaries affect interrupted generation in language models and introduces inference-time controls for reliable continuation, editing, and task switching. Better control over mid-generation interruptions can make interactive assistants and agent harnesses more predictable and easier for users to steer or halt safely. Because linear activation steering in Dampen and Amplify modes requires white-box access to open weights, we do not foresee unique societal risks beyond those common to general-purpose language model deployment.

\bibliography{references}
\bibliographystyle{icml2027}

\newpage
\appendix
\onecolumn
\section{Results by Benchmark}
\label{app:s5-full}

Table~\ref{tab:app-s5} reports unweighted mean pass rates across all 16 user-edit benchmarks (four each across Additions, Refinements, Error corrections, and Task switches; $n=50$ on Prose Edit and Wu Coding, $n=181$--$191$ on IFBench (combining 76 IFBench and 115 IFEval prompts before cut eligibility), $n=150$ on BFCL Live, DS-1000, BIG-Bench Mistake, GSM8K-SC, CRUXEval-O, MuSiQue-Ans, BFCL Switch, and StructEval History (switching from StructEval to MMLU-Pro History), $n=92$--$150$ on StructEval CSV, $n=83$--$150$ on BIRD-SQL WHERE, $n=14$--$144$ on MMLU-Pro Phil, $n=221$--$223$ on GSM8K $\to$ MMLU HA, and $n=16$--$148$ across 8/10 eligible models on DRIFT-Bench, where Gemma 3 27B and OLMo 3 32B had $0$ eligible pre-cut drafts) under five-layer interior reset steering, alongside compact inline \texttt{<update>} continuation.

\begin{table}[ht]
  \caption{Full 16-benchmark $\times$ 10-model interruption spectrum under five-layer interior reset steering (unweighted mean \% across all 10 eligible models, except DRIFT-Bench with 8 eligible models; Best reports the peak strength over all nine tested $\alpha$ values and change vs.\ $0.0$ in pp; Error corr.\ denotes Error corrections).}
  \label{tab:app-s5}
  \vskip 0.08in
  \centering
  \footnotesize
  \renewcommand{\arraystretch}{1.08}
  \setlength{\tabcolsep}{3.5pt}
  \begin{tabular}{llcccccccc}
    \toprule
    Category & Benchmark & Inline (compact) & $-1.5$ & $-0.5$ & $0.0$ & $+0.5$ & $+1.0$ & $+1.5$ & Best ($\Delta$) \\
    \midrule
    Additions & Prose Edit & 83.6 & 78.6 & 79.4 & 77.8 & 77.2 & 76.0 & 76.8 & -0.50 (+1.6) \\
    Additions & IFBench & 41.3 & 53.4 & 55.7 & 54.6 & 52.6 & 50.8 & 48.1 & -0.50 (+1.1) \\
    Additions & BFCL Live & 4.9 & 6.1 & 18.5 & 14.1 & 11.8 & 14.2 & 15.5 & -0.50 (+4.5) \\
    Additions & DS-1000 & 44.1 & 34.9 & 62.8 & 67.8 & 68.3 & 67.4 & 66.5 & +0.50 (+0.5) \\
    \midrule
    Refinements & DRIFT-Bench (8 models) & 39.2 & 31.9 & 37.2 & 39.5 & 41.0 & 44.0 & 45.5 & +1.50 (+6.0) \\
    Refinements & StructEval CSV & 49.9 & 34.9 & 62.1 & 62.4 & 65.4 & 65.8 & 64.9 & +1.00 (+3.4) \\
    Refinements & BIRD-SQL WHERE & 49.3 & 37.0 & 62.5 & 66.3 & 67.7 & 68.7 & 70.8 & +1.50 (+4.5) \\
    Refinements & MMLU-Pro Phil & 44.8 & 26.3 & 57.7 & 56.3 & 57.0 & 55.9 & 56.3 & -0.50 (+1.4) \\
    \midrule
    Error corr. & BB Mistake & 39.8 & 31.1 & 35.1 & 42.0 & 41.7 & 42.6 & 42.3 & +1.00 (+0.6) \\
    Error corr. & GSM8K-SC & 69.5 & 64.1 & 72.7 & 76.1 & 77.2 & 78.3 & 78.3 & +1.00 (+2.3) \\
    Error corr. & CRUXEval-O & 35.2 & 35.8 & 49.3 & 49.3 & 49.7 & 51.9 & 52.9 & +1.50 (+3.6) \\
    Error corr. & MuSiQue-Ans & 65.6 & 58.3 & 81.1 & 82.0 & 82.5 & 83.7 & 83.2 & +1.00 (+1.7) \\
    \midrule
    Task switches & GSM8K $\to$ MMLU HA & 35.1 & 29.4 & 60.4 & 61.9 & 65.3 & 66.7 & 66.0 & +1.00 (+4.8) \\
    Task switches & Wu Coding & 24.6 & 17.8 & 36.0 & 38.4 & 38.8 & 37.4 & 36.8 & +0.50 (+0.4) \\
    Task switches & BFCL Switch & 42.8 & 29.4 & 67.1 & 70.8 & 72.5 & 71.4 & 67.9 & +0.50 (+1.7) \\
    Task switches & StructEval Hist. & 36.6 & 33.2 & 58.6 & 58.5 & 58.6 & 57.5 & 56.9 & -0.25 (+0.1) \\
    \bottomrule
  \end{tabular}
\end{table}

\begin{figure}[ht]
  \centering
  \includegraphics[width=0.82\textwidth]{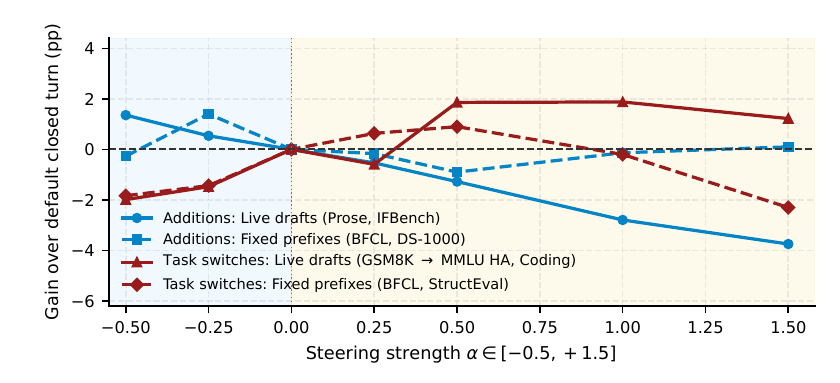}
  \caption{Live model drafts vs.\ fixed prefixes across Additions and Task switches (10 open models). The negative-to-positive steering direction flip holds whether the interrupted prefix was generated live or supplied as a fixed prefix.}
  \label{fig:app-strata}
\end{figure}

\section{Layer Selection and Normalization}
\label{app:ablation}

Table~\ref{tab:app-s4} compares five layer-selection and normalization recipes across five architectures (Mistral 24B, Gemma 4 off, Qwen3 32B, OLMo 3 32B, and Llama 3.3 70B). Selecting a five-layer window around the SNR peak on the calibration prompts inside the middle half $[\lceil N/4 \rceil, \lfloor 3N/4 \rfloor - 1]$ and dividing steering strength across those five layers prevents the collapse seen in fixed midpoint steering at $\alpha = +1.50$ on GSM8K $\to$ MMLU HA.

\begin{table}[ht]
  \caption{Layer-count and normalization ablation across five models (Mistral 24B, Gemma 4 off, Qwen3 32B, OLMo 3 32B, Llama 3.3 70B) at steering strength $|\alpha|=0.50$, plus GSM8K $\to$ MMLU HA at $+1.50$ showing fixed midpoint collapse.}
  \label{tab:app-s4}
  \vskip 0.08in
  \centering
  \footnotesize
  \renewcommand{\arraystretch}{1.10}
  \setlength{\tabcolsep}{4.0pt}
  \begin{tabular}{lcccccc}
    \toprule
    Layer selection recipe & \shortstack{Prose\\($-0.5$)} & \shortstack{IFBench\\($-0.5$)} & \shortstack{GSM8K-SC\\($+0.5$)} & \shortstack{GSM8K $\to$\\MMLU HA ($+0.5$)} & \shortstack{4-task\\Mean} & \shortstack{GSM8K $\to$\\MMLU HA ($+1.5$)} \\
    \midrule
    1-layer midpoint & 83.2 & 59.1 & 90.1 & 69.5 & 75.5 & 48.6 \\
    1-layer top SNR & 84.0 & 60.5 & 88.4 & 74.0 & 76.7 & 74.0 \\
    3-layer midpoint & 81.6 & 58.3 & 90.9 & 72.4 & 75.8 & 54.5 \\
    3-layer window around SNR peak & 83.6 & 59.5 & 88.9 & 73.2 & 76.3 & 74.9 \\
    \rowcolor{gray!10} 5-layer window around SNR peak (ours) & 83.6 & 60.9 & 88.0 & 73.0 & 76.4 & 75.2 \\
    \bottomrule
  \end{tabular}
\end{table}

\section{Effects of Strong Steering}
\label{app:s6-high}

Table~\ref{tab:app-s6} reports the full 10-model high-strength sweep from $\alpha = 0.00$ to $\alpha = +7.00$ across four overwrite benchmarks. Among the five strengths in this extended sweep, all four tasks scored highest at $\alpha = +1.50$, softened at $+3.00$, and collapsed at $+5.00$ and $+7.00$ (in the main nine-strength grid, GSM8K $\to$ MMLU HA peaks at $+1.00$). In addition, diagnosing low-baseline outliers in thinking models shows that on GSM8K $\to$ MMLU HA, all 214 empty extracted answers from Magistral Small 2509 ended with an end-of-sequence token without emitting \texttt{[/THINK]} (213 of those 214 raw outputs already contained an \texttt{<Answer>...</Answer>} tag inside the unclosed thought trace), a structural formatting termination failure unrelated to steering direction.

\begin{table}[ht]
  \caption{High steering strength sweep across all 10 models (unweighted mean \%). Performance peaks at $+1.50$, softens at $+3.00$, and collapses at $+5.00$ and $+7.00$.}
  \label{tab:app-s6}
  \vskip 0.08in
  \centering
  \footnotesize
  \renewcommand{\arraystretch}{1.10}
  \setlength{\tabcolsep}{5pt}
  \begin{tabular}{lccccc}
    \toprule
    Benchmark & $0.00$ & $+1.50$ & $+3.00$ & $+5.00$ & $+7.00$ \\
    \midrule
    BIRD-SQL WHERE (Refinement) & 66.3 & \textbf{70.8} & 69.3 & 48.3 & 38.5 \\
    CRUXEval-O (Error correction) & 49.3 & \textbf{52.9} & 51.1 & 41.5 & 26.8 \\
    GSM8K-SC (Error correction) & 76.1 & \textbf{78.3} & 75.9 & 65.8 & 46.9 \\
    GSM8K $\to$ MMLU HA (Task switch) & 61.9 & \textbf{66.0} & 61.9 & 51.8 & 26.3 \\
    \bottomrule
  \end{tabular}
\end{table}

\begin{figure}[ht]
  \centering
  \includegraphics[width=0.82\textwidth]{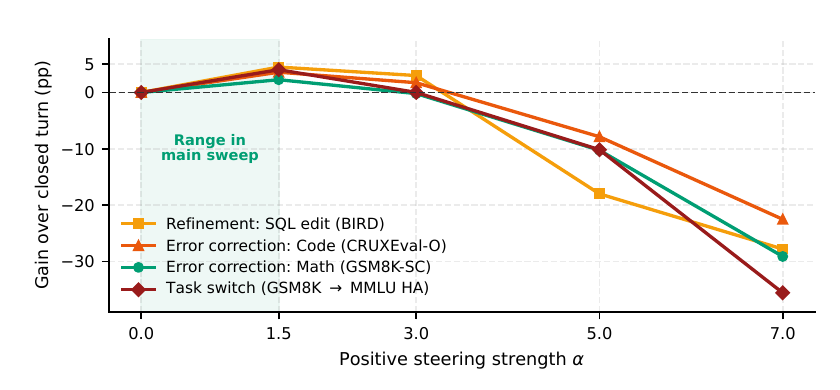}
  \caption{High-strength sweep from $\alpha = 0.00$ to $+7.00$ across all 10 models on four overwrite benchmarks (additions peak at negative strength and are omitted). Performance peaks inside the main-sweep range ($\alpha \le 1.50$) and collapses at $+5.00$ and $+7.00$.}
  \label{fig:app-high-alpha}
\end{figure}

\section{Open and Closed Turns for Additions}
\label{app:s7-l2}

Table~\ref{tab:app-s7} compares three open-turn inline update layouts (compact \texttt{\textbackslash n\textbackslash n<update>\{instruction\}</update>\textbackslash n\textbackslash n}, multiline \texttt{\textbackslash n<update>\textbackslash n\{instruction\}\textbackslash n</update>\textbackslash n}, and \texttt{<check>} update tags) against closed turns ($\alpha = 0.00$ and $-0.50$) across all 10 models on all four addition benchmarks. Across all four additions, unsteered closed turns average $53.6\%$ (and Dampen $-0.50$ averages $54.1\%$), compared with $43.5\%$, $41.6\%$, and $41.0\%$ for the compact, multiline, and \texttt{<check>} open layouts (the multiline and \texttt{<check>} runs used updated thinking budgets of 4,096 tokens vs.\ 1,024 on Prose Edit and 3,072 on IFBench controls).

\begin{table}[ht]
  \caption{Open-turn inline layout ablation on additions across all 10 models (unweighted mean \%; bold marks the $-0.5$ Dampen column). Keeping the turn open with compact \texttt{<update>}, multiline \texttt{<update>}, or \texttt{<check>} tags trails closed turns on average across the four addition tasks.}
  \label{tab:app-s7}
  \vskip 0.08in
  \centering
  \footnotesize
  \renewcommand{\arraystretch}{1.10}
  \setlength{\tabcolsep}{5pt}
  \begin{tabular}{lccccc}
    \toprule
    Addition benchmark & Closed ($0.0$) & Closed ($-0.5$) & Inline (compact) & Inline (multiline) & Inline \texttt{<check>} \\
    \midrule
    Prose Edit & 77.8 & \textbf{79.4} & 83.6 & 77.0 & 76.8 \\
    IFBench & 54.6 & \textbf{55.7} & 41.3 & 41.9 & 41.0 \\
    BFCL Live & 14.1 & \textbf{18.5} & 4.9 & 8.1 & 5.4 \\
    DS-1000 & 67.8 & \textbf{62.8} & 44.1 & 39.4 & 40.9 \\
    \bottomrule
  \end{tabular}
\end{table}

\section{Steering During Reasoning}
\label{app:pilots}

Table~\ref{tab:app-p3} summarizes steering schedules across all four reasoning model configurations (Gemma 4 ON, Cascade 2 30B, Qwen3 32B, and OLMo 3 32B). Steering through the full continuation stream, including the internal thought block, outperforms restricting steering to the boundary token or to the boundary plus tokens emitted outside reasoning on both non-ceiling benchmarks (CRUXEval-O and GSM8K $\to$ MMLU HA).

\begin{table}[ht]
  \caption{Steering schedule across four reasoning model configurations (Gemma 4 ON, Cascade 2 30B, Qwen3 32B, OLMo 3 32B; unweighted mean \%). Steering through the full stream, including the internal thought trace, beats steering only at the boundary or at the boundary plus outside reasoning.}
  \label{tab:app-p3}
  \vskip 0.08in
  \centering
  \footnotesize
  \renewcommand{\arraystretch}{1.10}
  \setlength{\tabcolsep}{5pt}
  \begin{tabular}{lcccc}
    \toprule
    Benchmark & Closed ($0.0$) & Boundary only & Boundary + outside reasoning & Full stream \\
    \midrule
    BIRD-SQL WHERE (Refinement) & 98.0 & 97.9 & 97.9 & \textbf{98.0} \\
    CRUXEval-O (Error correction) & 82.0 & 83.0 & 82.2 & \textbf{83.7} \\
    GSM8K $\to$ MMLU HA (Task switch) & 74.8 & 74.8 & 74.9 & \textbf{76.1} \\
    \bottomrule
  \end{tabular}
\end{table}

\begin{figure}[ht]
  \centering
  \includegraphics[width=0.78\textwidth]{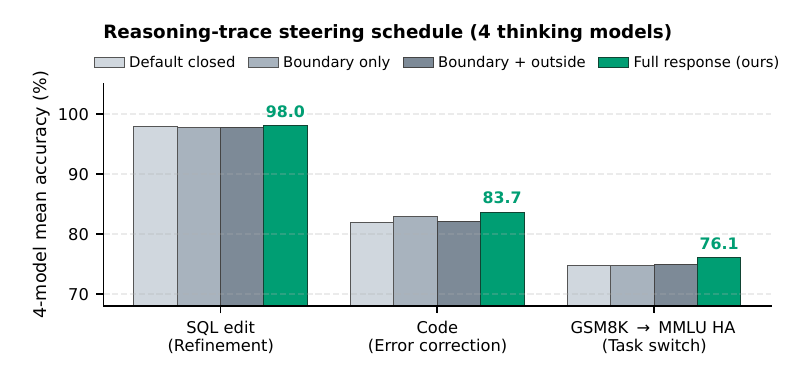}
  \caption{Steering schedule across four reasoning model configurations (Gemma 4 ON, Cascade 2 30B, Qwen3 32B, and OLMo 3 32B). Steering through the full response outperforms steering only at the turn boundary or at the boundary plus outside reasoning on both non-ceiling benchmarks (CRUXEval-O and GSM8K $\to$ MMLU HA).}
  \label{fig:app-thinking}
\end{figure}

\section{Prose Evaluation and Model Comparisons}
\label{app:prose-audit}

To verify that inline assistant updates do not silently trade prose quality for planning outlines, we applied a rule-based classifier to the continuation text alone across 900 outputs (50 prompts, six methods, and three models: Mistral 24B, Gemma 4 off, and Llama 3 8B) and selected 58 examples (29 triggered, 29 untriggered) for manual review. A pass required both a valid prose continuation and literal compliance with the requested edit. Across Mistral 24B, Gemma 4 off, and Llama 3 8B, guided inline updates passed on only $3/50$ ($6.0\%$), $0/50$ ($0.0\%$), and $1/50$ ($2.0\%$) prompts, whereas unguided inline updates passed on $45/50$, $45/50$, and $44/50$, and unsteered closed turns passed on $43/50$, $49/50$, and $49/50$ (in the 10-model sweep at $\alpha = -0.50$, closed turns with Dampen pass on $92.0\%$, $100.0\%$, and $96.0\%$ for those three models).

\begin{figure}[ht]
  \centering
  \includegraphics[width=0.82\textwidth]{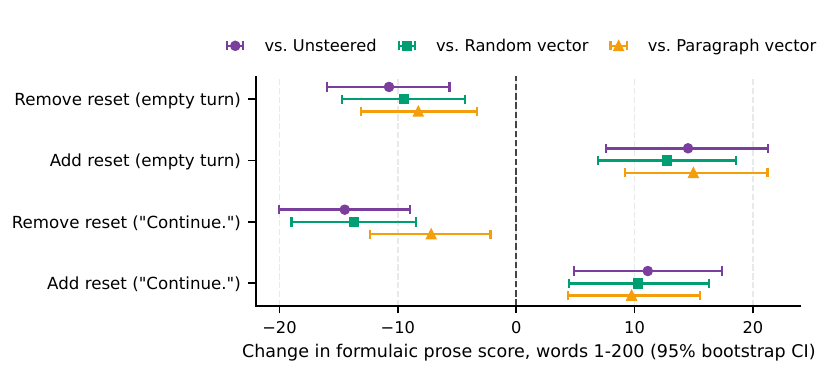}
  \caption{Bidirectional causal control of 200-word formulaic prose (EQ-Bench Slop Score) on Qwen2.5 14B Instruct ($42$ to $50$ paired outputs reaching 200 words per contrast). Subtracting the five-layer reset vector from closed turns reduces formulaic writing, whereas adding it to open turns reproduces it, with 95\% bootstrap CIs remaining significant against unsteered, norm-matched random, and paragraph-break vector controls.}
  \label{fig:app-prose}
\end{figure}

Across our three matched Base and Instruct pairs (Llama 3 8B, Qwen2.5 14B, and Mistral 7B v0.3), content-token KL for the empty user turn rose from Base to Instruct by $+0.057$, $+0.157$, and $+0.050$ nats over tokens 2 through 64, exceeding both non-chat controls (paragraph breaks and \texttt{Plain User / Assistant} dialogue) in every family. Paired stream SNR across the middle half of decoder layers rose by $+0.52$, $+0.63$, and $+0.19$ in those same three families, and peak boundary SNR shifted into the middle half in Llama 3 8B ($31 \to 13$) and Qwen2.5 14B ($47 \to 29$; stream peak $2 \to 28$). Note that Qwen2.5 14B Base and Instruct checkpoints differ in shipped configuration context length and RMSNorm epsilon, and all released Base and Instruct pairs bundle supervised fine-tuning with preference optimization together. Figure~\ref{fig:app-prose} plots the full bidirectional causal prose reversal on Qwen2.5 14B Instruct across all three control comparisons (five layers around peak boundary SNR excluding the first and last layers, applying the full boundary shift and half the stream shift per layer).

\section{Reproducibility Details}
\label{app:repro}

Figure~\ref{fig:overview} is a schematic; we summarize the experimental settings below. For Bypass evaluations (Hermes Agent v0.14.0 and inline \texttt{<check>}), every model configuration is evaluated with one draw per item at temperature $0.7$ and $\text{top\_p}=0.95$ (stripping a single outer Markdown fence when scoring Python Pass@1). For inline checking, we append \texttt{<check>} at cut $t$, enforce a maximum length of 256 tokens before closing \texttt{</check>} if needed, use symmetric \texttt{min\_new\_tokens=1} across all arms, and strip the \texttt{<check>...</check>} span prior to evaluation. After truncation in Hermes Agent v0.14.0, the patched harness resumes directly from the partial assistant message without appending a user continuation prompt. For the user-edit experiments, we estimated separate boundary and stream shifts by subtracting open-turn activations from activations following a fixed continuation request (\texttt{"Continue the writing where you left off. Respond only with the next piece of prose. Do not repeat or summarize anything already written."}), using 40 training drafts per fold for Prose Edit and reusing one 50-draft estimate per model across the other 15 benchmarks.

\end{document}